\documentclass[10pt,twocolumn,letterpaper]{article}
\usepackage[pagenumbers]{cvpr}
\graphicspath{{figures/}}
\usepackage{float}
\definecolor{linkblue}{rgb}{0.21,0.49,0.74}
\usepackage[breaklinks,colorlinks,allcolors=linkblue]{hyperref}
\hypersetup{
  pdftitle={What Lies Beyond Cross-View Correspondence? A Benchmark for Satellite-Ground Observation Aggregation and Urban Modeling},
  pdfsubject={GeoCouple benchmark and construction protocol},
  pdfkeywords={GeoCouple, satellite-ground imagery, benchmark, urban modeling},
  pdfauthor={Panwang Xia, Qiong Wu, Pufeng Huang, Changjun Zhu, Yi Liu, Mingtao Xiong, Zhi Zheng, Yongjun Zhang, Yi Wan}
}
\title{What Lies Beyond Cross-View Correspondence? A Benchmark for Satellite-Ground Observation Aggregation and Urban Modeling}
\author{Panwang Xia\textsuperscript{1,*}\quad Qiong Wu\textsuperscript{1,*}\quad Pufeng Huang\textsuperscript{1,*}\quad Changjun Zhu\textsuperscript{1}\quad Yi Liu\textsuperscript{1}\\
Mingtao Xiong\textsuperscript{1}\quad Zhi Zheng\textsuperscript{2}\quad Yongjun Zhang\textsuperscript{1}\quad Yi Wan\textsuperscript{1,$\dagger$}\\[3pt]
\textsuperscript{1}Wuhan University\quad \textsuperscript{2}The Hong Kong Polytechnic University\\
{\small \textsuperscript{*}Equal contribution.\quad \textsuperscript{$\dagger$}Corresponding author.}\\
{\tt\small yi.wan@whu.edu.cn}}

\date{}

\begin{document}
\maketitle
\begin{abstract}
Satellite and ground imagery provide complementary views of urban environments, yet their joint use requires reliable geometric relationships across viewpoints. While existing cross-view benchmarks have substantially advanced image retrieval and localization, their evaluation protocols primarily focus on establishing correspondences and estimating camera poses, with limited emphasis on organizing spatially aligned observations for broader geographic applications. Beyond localization, an important question remains: how can dispersed cross-view observations be reliably aligned and assembled to support urban modeling and analysis?
We introduce a benchmark and a standardized construction protocol for aggregating satellite and ground observations into shared geographic scenes. Using dense aerially reconstructed point clouds as a common 3D reference, the protocol refines ground-camera poses and aligns satellite imagery within a unified coordinate system. It further establishes consistent procedures for observation organization, registration provenance, and quality control, enabling reproducible construction and extension to additional regions.
Building on this foundation, we benchmark cross-view retrieval and metric localization to evaluate the spatial associations underlying data aggregation. We further investigate regional 3D generation and reconstruction to examine how geometrically aligned ground observations can complement satellite imagery for urban modeling. Together, our benchmark and construction protocol provide a reusable foundation for extending cross-view research from correspondence and localization toward the aggregation and joint use of geographic observations.
\end{abstract}

\section{Introduction}
\label{sec:intro}

Satellite and ground imagery offer complementary observations for urban remote sensing: overhead images reveal regional layout, while ground photographs show facades and street-level details. Their joint use supports semantic understanding and reconstruction from georeferenced imagery~\cite{ye2024sg,turkulainen2026crossviewsplatter}. Cross-view retrieval, or cross-view geo-localization (CVGL), associates a ground photograph with a satellite region~\cite{shi2019spatial,deuser2023sample4geo,zhu2021vigor}. Metric localization addresses 3DoF cross-view localization (CVL) by estimating planar position and heading~\cite{shi2022beyond,shi2023boosting,xia2025fg}. Beyond these capabilities, what can geographically associated observations contribute to remote sensing, and how should that contribution be evaluated?

\begin{figure*}[!t]
\centering
\includegraphics[width=\textwidth]{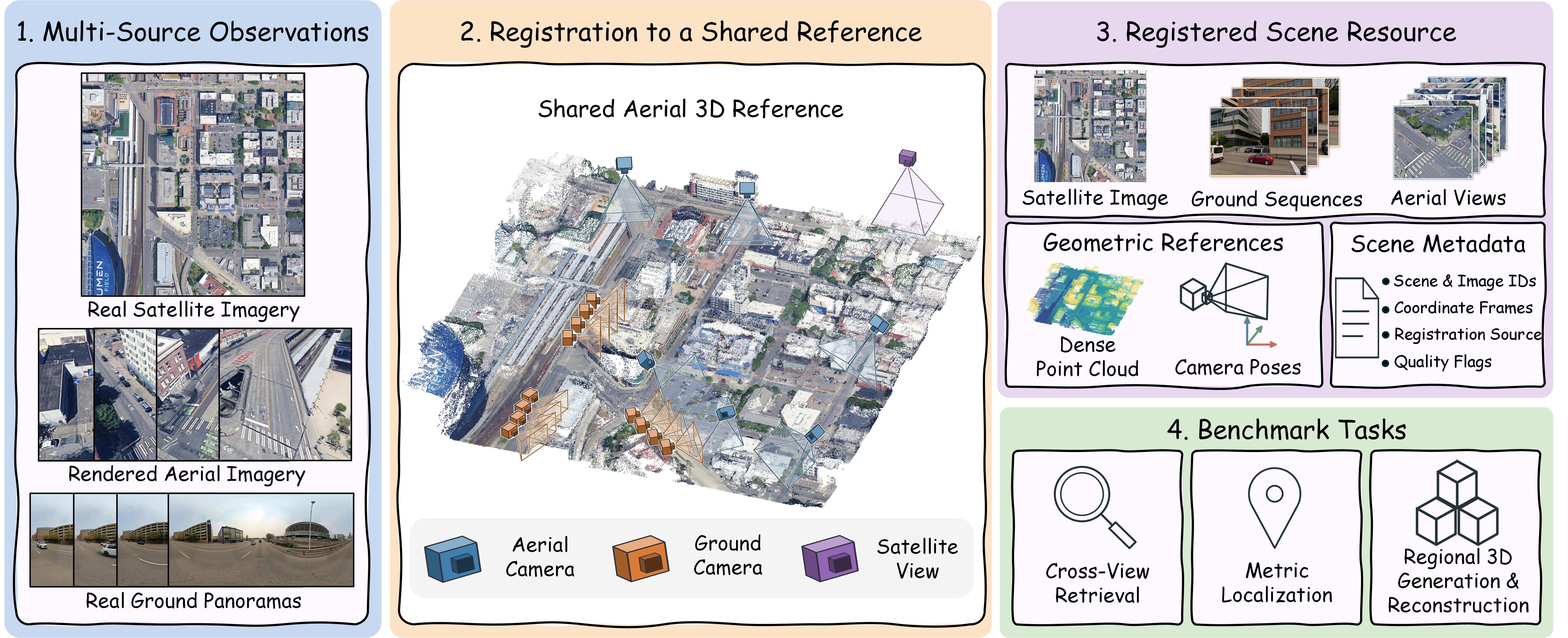}
\caption{From correspondence to observation aggregation. A common aerial 3D reference connects real satellite imagery and ground panoramas. Camera registration, geographic transforms, observation identities, and provenance form a reusable scene resource for cross-view retrieval, metric localization, and 3D urban modeling.}
\label{fig:overview}
\end{figure*}

Urban modeling in remote sensing seeks coherent representations of buildings, streets, and their spatial relationships across blocks and neighborhoods. Ground imagery can enrich these regional models when observations from multiple streets and viewing directions are assembled in the same geographic frame. Evaluation must therefore address their geographic association, camera placement, and the geometry and appearance of the resulting model. Retrieval and metric localization associate observations with candidate regions and initialize camera placement. Further 6DoF registration provides viewing geometry for joint modeling.

Existing resources address different parts of this setting. VIGOR and OpenCVL organize map association and camera-localization evaluation~\cite{zhu2021vigor,xia2026opencvl}. AerialMegaDepth supports geometric learning with registered ground and aerial images~\cite{vuong2025aerialmegadepth}. CrossGeo derives ground poses from provider metadata and selects overlapping cross-view tuples for joint 3D recovery and camera estimation~\cite{wang2026cross3r}, while Cross-View Splatter defines satellite-assisted view synthesis from georeferenced context images~\cite{turkulainen2026crossviewsplatter}. Meeting this regional goal requires observation pools, a map search space, registered cameras, and shared references for evaluating model outputs. GeoCouple specifies how these components are constructed and evaluated together.

We introduce GeoCouple, a benchmark and construction protocol designed around these requirements (Fig.~\ref{fig:overview}). Known-camera Google Earth Studio renderings yield an aerial 3D reference for correcting real ground-camera poses and aligning satellite maps. Geometric screening is complemented by pose correction to register usable observations along street routes. Accepted panoramas retain route organization, full reference-camera poses, and original identities, connecting multiple streets within a common regional resource. The protocol specifies scene organization, registration, quality checks, and evaluation roles, allowing selected inputs to change while regional references and target identities remain fixed. Available imagery and aerial renderings support construction without a dedicated ground LiDAR survey. The same conventions guide extension to additional regions with suitable imagery.

GeoCouple instantiates this specification in 159 scenes across four cities, with 31.62\,km$^2$ of nonduplicated satellite footprint and 15,609 unique ground queries. All 159 scenes form the benchmark test collection. We evaluate pretrained retrieval, metric localization, and 3D generation models without fine-tuning on GeoCouple. The same scene resources support spatial-association tests and regional model evaluation using construction-time reference cameras. The benchmark and complete data-construction and evaluation code will be made publicly available.

Our contributions are (i) a benchmark design that translates regional observation-aggregation needs into requirements for data organization, geometry, and model evaluation, (ii) a construction protocol and four-city resource combining ground-camera correction against an aerial reference with multi-route regional organization, and (iii) complementary evaluation settings and pretrained baselines for cross-view retrieval, metric localization, and regional geometry and appearance.

\section{Related Work}
\label{sec:related}

Cross-view geo-localization (CVGL) associates ground and overhead images through spatial aggregation and learned representations~\cite{shi2019spatial,deuser2023sample4geo}, including satellite-drone matching~\cite{wu2024camp,xia2024enhancing}. CVUSA and CVACT establish centered panorama-map retrieval~\cite{zhai2017predicting,liu2019lending}. VIGOR, DReSS, and image-set formulations broaden the spatial relationships under evaluation~\cite{zhu2021vigor,xia2025cross,wu2024cross}. Cross-view localization (CVL) estimates camera position and heading using geometric alignment and fine-grained correspondences~\cite{shi2023boosting,fervers2023uncertainty,xia2025fg}, including weakly supervised settings~\cite{shi2024weakly}. DReSS-D adds panoramic depth for slice-based localization and reliability validation~\cite{zhang2026sliceloc}.

Reliable camera supervision is central to these tasks. OpenCVL combines ZOD vehicle imagery and Mapillary observations, using LiDAR-supported reference images to correct in-the-wild poses for fine-grained localization~\cite{xia2026opencvl}. Its design addresses scaling localization with diverse imagery and reliable test labels. GeoCouple asks how geographically associated observations can support regional remote-sensing applications, defining the scene organization and modeling references needed to study this direction. Related resources connect panoramas to city CAD in HoliCity and satellite-street imagery to building annotations in OmniCity~\cite{zhou2020holicity,li2023omnicity}. AerialMegaDepth registers ground photographs with mesh-rendered aerial imagery for geometric learning and view synthesis~\cite{vuong2025aerialmegadepth}.

Cross-view reconstruction resources connect complementary viewpoints. CrossGeo derives ground-camera poses from provider metadata and selects six-image satellite/aerial/ground tuples by voxel overlap for joint reconstruction and camera estimation with Cross3R~\cite{wang2026cross3r}. Cross-View Splatter georeferences reconstruction datasets and selects ground context and targets by visible-point overlap for satellite-assisted view synthesis~\cite{turkulainen2026crossviewsplatter}. GeoCouple refines real ground-camera poses against a common aerial reference and retains accepted panoramas along street routes within each region. This construction supports retrieval, metric localization, and regional model evaluation on shared observations. Table~\ref{tab:resources} compares the resources' native construction and evaluation choices.

Image-based 3D methods estimate geometry and cameras through pointmaps and correspondences~\cite{wang2024dust3r,leroy2024grounding,wang2025vggt}. X-VGGT augments AerialMegaDepth with satellite imagery for training and evaluates joint georeferencing on separate datasets~\cite{shatwell2026xvggt}. Satellite-conditioned generation provides another route to urban modeling~\cite{liu2025earthcrafter,qian2026sat3dgen}. GeoCouple supplies reference DSMs and held-out ground views for evaluating existing generators, with registered ground observations supporting additional input comparisons. To distinguish the tasks, we use cross-view retrieval for CVGL and metric localization for 3DoF CVL throughout this paper.

\section{Benchmark Design and Construction}
\label{sec:benchmark}

\subsection{Geographic scenes as the reusable unit}
GeoCouple organizes regional observation aggregation around geographic scenes. Each scene contains a satellite footprint, ground panoramas along multiple routes, a shared aerial 3D reference, and registered cameras. These elements support complementary research questions: associating photographs with maps, estimating planar camera positions and headings, and assessing regional model geometry and appearance. Original panorama identities connect the task records. Table~\ref{tab:resources} compares the organization and evaluation scope of existing resources.

\begin{table*}[!t]
\caption{Dataset design for regional satellite-ground observation aggregation. GeoCouple combines refined ground poses, multi-route regions, shared 3D geometry, and retrieval, metric localization, and modeling evaluation. Refinement uses image-to-3D constraints, with source-reconstruction poses marked Inherited. DoF describes supplied labels, including geotags and north alignment for planar poses. R/Retr.: retrieval, Loc.: metric localization. aerialMD: AerialMegaDepth.}
\label{tab:resources}
\centering\small
\setlength{\tabcolsep}{2pt}
\begin{tabular*}{\textwidth}{@{\extracolsep{\fill}}lllllll@{}}
\toprule
 & \multicolumn{2}{c}{Observation organization} & \multicolumn{2}{c}{Ground-camera geometry} & \multicolumn{2}{c}{Labels and evaluation}\\
\cmidrule(lr){2-3}\cmidrule(lr){4-5}\cmidrule(lr){6-7}
Resource & Unit & Ground grouping & Pose refined? & 3D reference & R / pose labels & Main focus\\
\midrule
CVUSA~\cite{zhai2017predicting} & Pair & Per image & No & - & R+3DoF & Retrieval\\
CVACT~\cite{liu2019lending} & Pair & Per image & No & - & R+3DoF & Retrieval\\
VIGOR~\cite{zhu2021vigor} & Map tile & Per image & No & - & R+3DoF & Retr./Loc.\\
DReSS~\cite{xia2025cross} & Map tile & Per image & No & - & R+3DoF & Retr./Loc.\\
DReSS-D~\cite{zhang2026sliceloc} & Map tile & Per image & No & Pano depth & R+3DoF & Loc.\\
OmniCity~\cite{li2023omnicity} & Location & Per site & No & Footprint+height & Geo-tags & Semantics\\
OpenCVL~\cite{xia2026opencvl} & Frame/route & Routes & Yes & LiDAR & 6DoF & Loc.\\
aerialMD~\cite{vuong2025aerialmegadepth} & Landmark & Unordered & Yes & Aerial MVS & 6DoF & Recon./NVS\\
CrossGeo~\cite{wang2026cross3r} & Region/tuple & Overlap tuples & No & Aerial MVS & 6DoF & 3D/pose\\
Cross-View Splatter~\cite{turkulainen2026crossviewsplatter} & Scene & Multi-view & Inherited & COLMAP & 6DoF & NVS\\
Sat-MegaDepth~\cite{shatwell2026xvggt} & Scene/set & Unordered & Inherited & Aerial MVS & 6DoF & 3D/geo. train\\
\midrule
GeoCouple & Region & Multi-route & Yes & Aerial MVS & R+6DoF & Retr./Loc./3D\\
\bottomrule
\end{tabular*}
\end{table*}

\begin{figure}[!t]
\centering
\includegraphics[width=\linewidth]{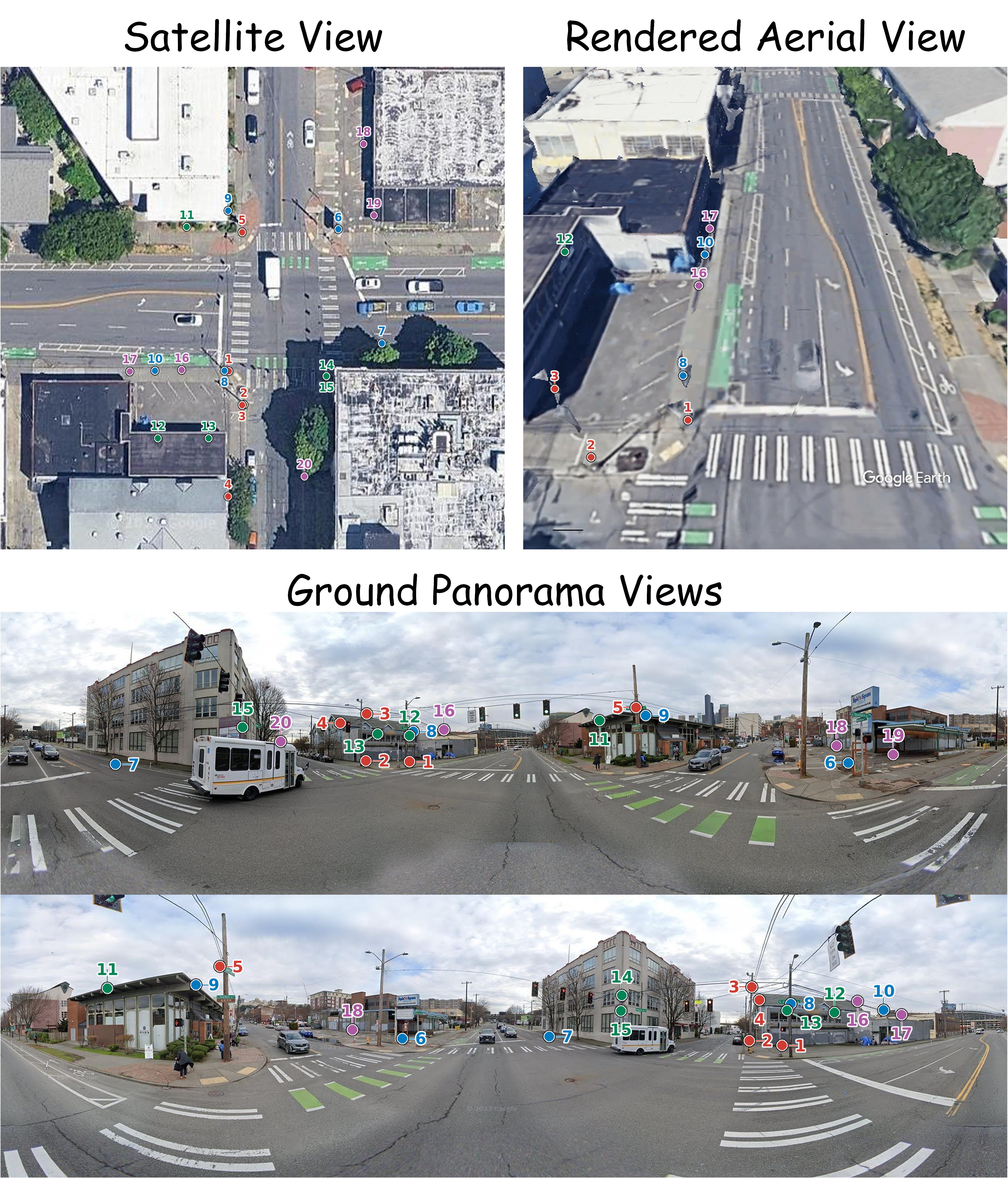}
\caption{Cross-view geometric verification. Common point identifiers show projections of the same reference-cloud points into satellite imagery, a GES rendering, and two ground panoramas. The projections provide a visual check of registration across viewpoints and their projection models.}
\label{fig:crossview}
\end{figure}

Existing resources emphasize map association, camera localization, semantic understanding, or reconstruction and view synthesis. For regional observation aggregation, these resources motivate three joint requirements: geographic context and coverage across multiple streets, geometric registration of maps and cameras to a common reference, and fixed regional references and held-out observations for evaluating model outputs. Pose correction makes accepted observations geometrically compatible, route organization preserves complementary coverage, and stable targets allow observation subsets and modeling methods to be compared over the same region. GeoCouple specifies these requirements together, so that the same regional resource supports evaluating where observations belong and how models represent the scene.

Reported ground-camera poses can disagree with the scene geometry. We refine them against the aerial reference and revisit cases requiring intervention with manual correspondences before benchmark qualification. Accepted panoramas retain their street-route order, full camera annotations, and original identities, forming a regional observation pool. Retrieval and metric localization assess geographic association and planar placement, while construction-time 6DoF cameras provide viewing geometry for model assessment. Selected inputs can change without redefining the reference region or target identities.

Ground panoramas come from Google Street View, and satellite mosaics are assembled from georeferenced map tiles. Sequences record spatial order along roads, independent of acquisition time.

\subsection{Registration to a shared reference}
We construct the common 3D reference from known-camera Google Earth Studio renderings, following the rendered-view reconstruction approach used in AerialMegaDepth~\cite{vuong2025aerialmegadepth}. Nadir views cover roofs and block layout, while oblique cross-strip views expose street-facing surfaces (Fig.~\ref{fig:crossview}). Candidate routes are screened using valid rendered coverage and real-to-rendered matching support. Camera poses come from rendering metadata, and perspective intrinsics from image resolution and field of view. We convert these cameras into a metric frame and retain their poses and intrinsics during COLMAP triangulation and dense reconstruction~\cite{schoenberger2016sfm,schoenberger2016mvs}. The cloud inherits the rendering cameras' baseline and scale. Multi-view stereo and geometric-consistency fusion recover reference surfaces. Camera-export checks verify centers and directions against source parameters. Ground cameras and satellite maps are registered to this shared reference.

\begin{figure*}[!t]
\centering
\includegraphics[width=\textwidth]{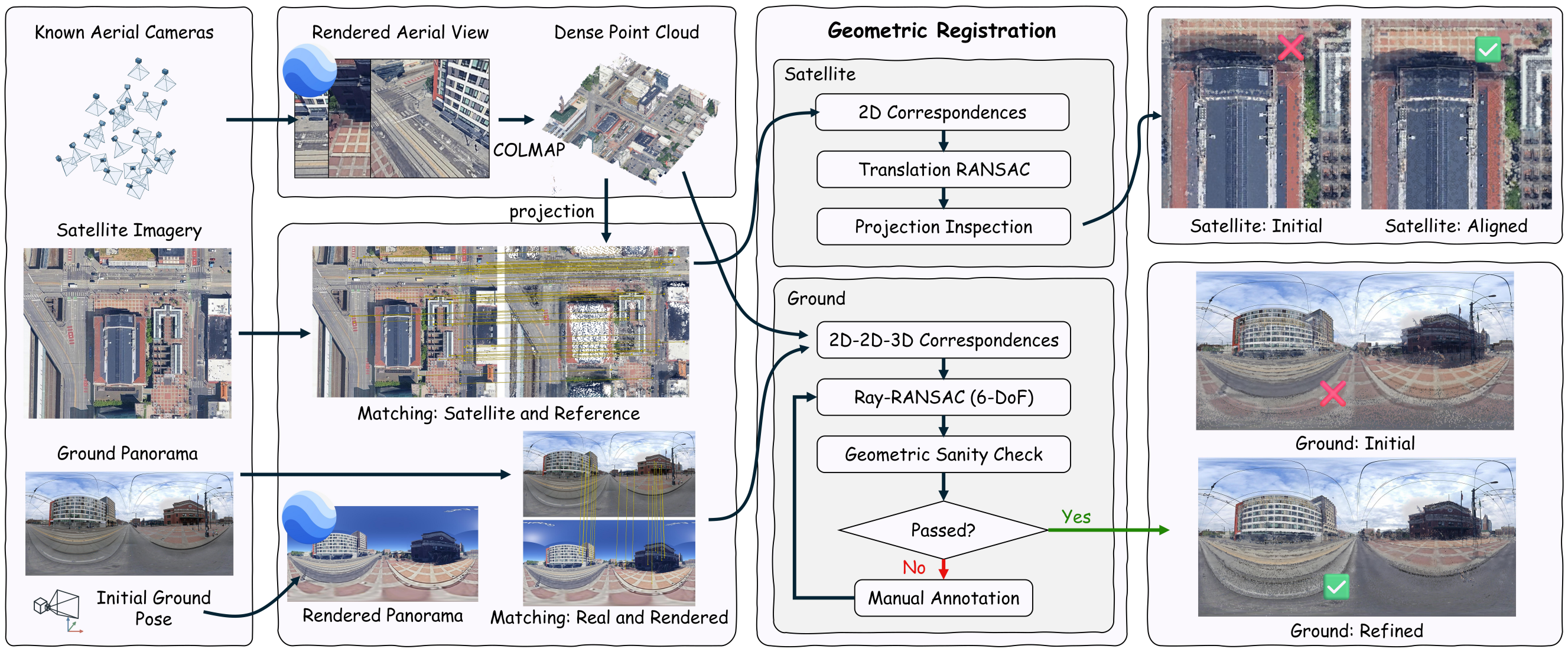}
\caption{Construction protocol. Known-pose aerial views yield a dense reference. Ground registration associates real and reference-rendered image points with 3D points and solves panoramic camera poses. Satellite alignment estimates a 2D translation after geographic mapping. Automatic and manual paths retain their status and correspondence provenance. Before/after projections show registration against the shared reference.}
\label{fig:construction}
\end{figure*}

To construct camera labels relative to this reference, ground registration matches a real panorama to a reference panorama rendered at its initial camera estimate. A nearest-range buffer links valid reference pixels to world coordinates and original point identities, yielding 2D-2D-3D correspondences. We formulate 6DoF camera registration as a panoramic perspective-n-point (PnP) problem, solved by Ray-RANSAC using bearing rays and angular consensus. Bearing angles account for the different geometric meaning of equal pixel displacements at different panorama latitudes. The construction retains height, roll, and pitch alongside planar position and heading. These are reference annotations for projection and modeling, while metric localization baselines evaluate the planar subset. For the ground and aerial cameras, the projection relationship is
\begin{equation}
\mathbf{u}_{ij}\simeq\pi_i(R_i\mathbf{X}_j+\mathbf{t}_i),
\label{eq:camera_relation}
\end{equation}
Here $\mathbf X_j\in\mathbb R^3$ is reference point $j$, $\mathbf u_{ij}\in\mathbb R^2$ its observed pixel in image $i$, and $(R_i,\mathbf t_i)$ the world-to-camera rotation and translation. The projection $\pi_i$ uses that image's camera model, including equirectangular projection for panoramas. The geographic reference uses East/North/Up with a recorded origin for both 3D points and camera poses. Camera rotations and centers are transformed together to preserve the projection relationship.

Satellite alignment corrects a residual offset after geographic mapping. The north-aligned mosaic and its recorded footprint define orientation and scale, and the aerial reference is projected into the same map frame. Full-map correspondence checks motivate treating the dominant remaining misalignment as a translation. LoFTR~\cite{sun2021loftr} matches provide spatially distributed support for translation RANSAC, whose consensus median determines the offset. Resized-image offsets are converted to original resolution. The mapping retains the geographic bounding box: world-to-image projection adds the residual, and the inverse subtracts it. Retrieval crops, camera labels, and modeling queries use the corrected coordinates. Satellite imagery remains a georeferenced map, while aerial and ground views retain their calibrated camera models.

Quality control combines numerical screening with manual projection inspection, as in OpenCVL~\cite{xia2026opencvl}. We project the dense reference cloud into corrected ground panoramas and satellite maps to inspect agreement with visible building and street structures under each observation's camera model. Figures~\ref{fig:crossview} and \ref{fig:construction} document cross-view projections and before/after alignment, with further examples from all four cities in Supplementary Fig.~S1. Automatic solutions are screened by fitting residuals and pose changes. Cases requiring correction receive manual correspondences and Ray-RANSAC re-estimation. Manual solutions also undergo sanity checks, with rejected cases returned for annotation and estimation. Retrieval and metric localization use panoramas with accepted automatic or manual image-to-3D registration and sufficient map coverage. Poses propagated from neighboring frames or retained only as fallback estimates are excluded. Registration status and fitting support are retained. Internal ray consistency and label sensitivity are also examined in the supplementary material.

\subsection{Dataset scope and organization}

\begin{figure}[!t]
\centering
\includegraphics[width=\linewidth]{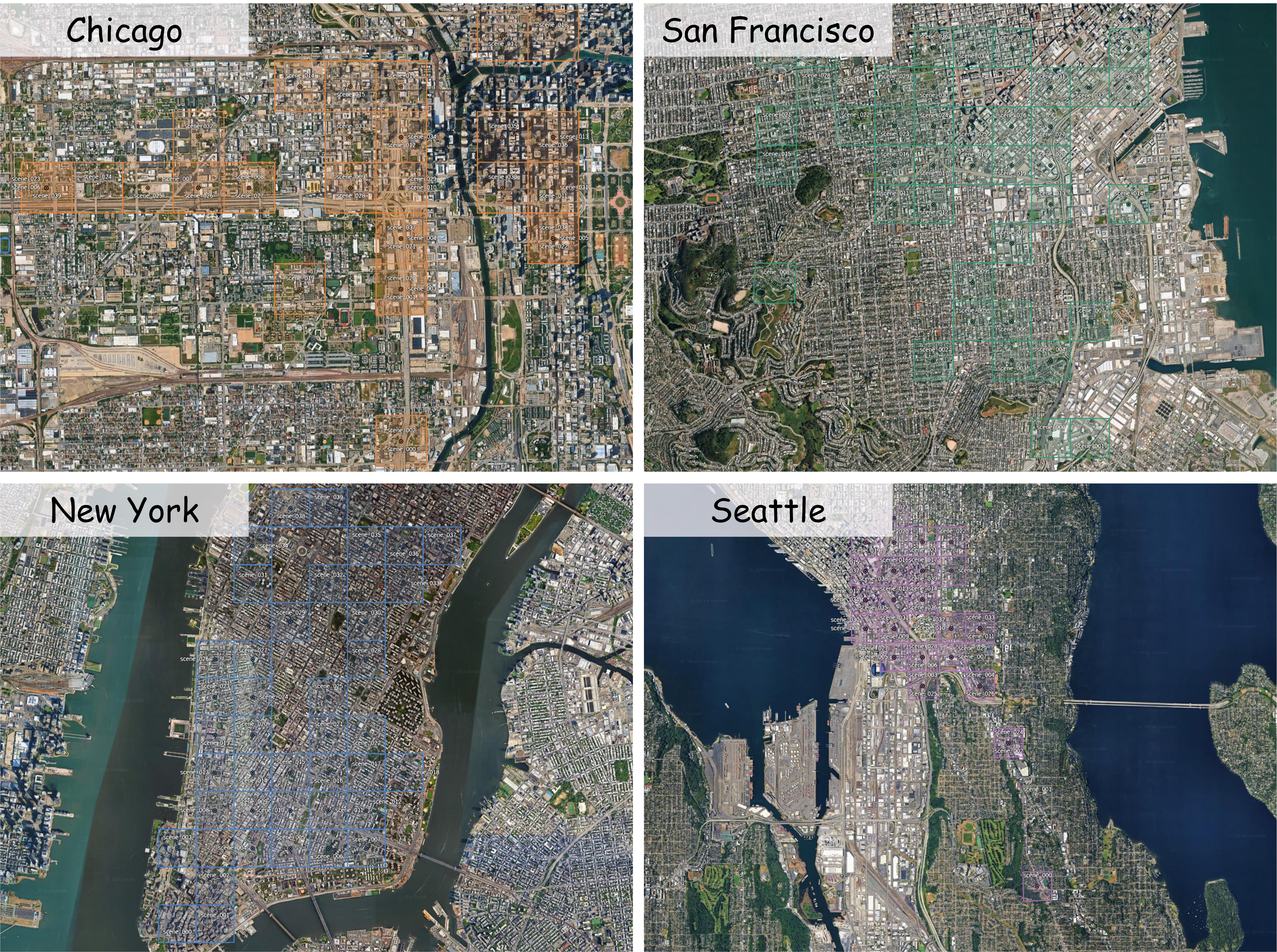}
\caption{Geographic distribution of GeoCouple scenes across Chicago, San Francisco, New York, and Seattle. Colored boxes mark sampled scene footprints and are labeled with scene IDs.}
\label{fig:distribution}
\end{figure}

GeoCouple contains 159 scenes: 40 each in Chicago, New York, and San Francisco, and 39 in Seattle (Fig.~\ref{fig:distribution}). Each has a nominal $500\!\times\!500$\,m planning extent, with actual footprints recorded separately. Pose and coverage qualification yields 15,609 unique retrieval and metric localization queries. Modeling uses 1,249 scene-local target records, or 1,097 unique panoramas, yielding 11,241 perspective views.

The 159 scenes cover 31.62\,km$^2$ of satellite footprint after removing overlaps. Scenes with overlapping footprints or shared panoramas are linked for grouped statistical analysis. These links track dependence between scene records while preserving the full collection for testing. Retrieval and metric localization count each panorama ID once. Modeling averages views within scenes and then scenes equally. Uncertainty estimates resample geographic groups, keeping linked scenes together. If a panorama is present in multiple scenes, each record retains its original ID and scene-specific role. It remains one physical observation even when used in more than one regional package.

Task lists identify the query, source, and target images and link them to their registered cameras. Scene bounds and reference geometry define the area evaluated, while route records show where ground images were collected. Original panorama IDs connect records across tasks and scenes. This lets researchers change source selections while preserving the regional reference and evaluation targets.

All 159 scenes are used for testing pretrained models. GeoCouple has no training or validation partition. Geographic grouping tracks shared observations and overlapping regions for statistical analysis across scenes.

New regions can be added with the same collection, reconstruction, and registration steps. Each new scene must include its imagery, aerial reference, camera parameters, coordinate transforms, and original panorama IDs. The number and spacing of routes and aerial views can vary with the imagery available in that region. Registration results and acquisition settings are saved alongside the scene. Ground cameras must pass the registration checks before entering retrieval and metric localization. Source and target panoramas remain distinct within each modeling scene, and target cameras retain their full 6DoF annotations. Evaluation keeps the query and target lists, camera settings, masks, and averaging rules fixed. Researchers can then change the input observations or modeling method and evaluate against the same regional reference and target images. These records also identify the observations and settings used in each comparison.

\section{Benchmark Tasks and Evaluation}
\label{sec:protocols}

GeoCouple evaluates cross-view retrieval, metric localization, and regional surface height and ground-view rendering. Modeling uses registered observation locations and orientations under the rendering convention below. Full 6DoF labels also support future pipelines that use retrieval and metric localization for initialization, followed by cross-view reconstruction such as Cross3R~\cite{wang2026cross3r} for registration before joint modeling. The current evaluations fix queries or targets, allowed inputs, and aggregation.

\subsection{Retrieval and metric localization}
Cross-view retrieval searches 25,018 distinct $71\!\times\!71$\,m map crops across all four cities without city or GPS filtering. Maps use a 35.5\,m stride with boundary completion and geographic deduplication. Following VIGOR's designated-positive recall convention~\cite{zhu2021vigor}, each query has one positive: the covering map with the nearest center, using fixed-ID tie-breaking. Other maps count as negatives for R@$K$, without a separate semi-positive category. R@$K$ tests the positive's presence among the first $K$ maps, with $K=250$ for R@1\%. Hit@1 additionally tests whether the top map covers the reference camera, including covering maps other than the designated positive.

The Known setting supplies the full reference rotation to north-align and level panoramas. The Unknown setting retains raw panoramas without reference orientation. Unknown retrieval evaluates 16 fixed horizontal shifts at $22.5^\circ$ intervals, ranking each map by its maximum cosine similarity. This requires 16 query evaluations.

Correct-map metric localization supplies the designated $71$\,m map, but withholds reference XY. Unknown additionally requires yaw estimation from the raw panorama. Position error uses great-circle distance after converting map-local predictions to latitude/longitude. Heading error is the wrapped absolute difference in $[0,180^\circ]$, measured clockwise from north. We report position/yaw means and medians and joint success with strict $e_{xy}<5$\,m and $e_\theta<5^\circ$.

Retrieved-map metric localization further assesses camera placement when maps come from retrieval. The localizer predicts one pose for each of the top $K\in\{1,5,10\}$ maps. As a supporting analysis, a geometric-consistency rule selects among these frozen predictions. Every query is scored, including wrong-city and missing-positive cases. Selection uses predictions alone, while reference labels score the result and define an analysis-only oracle. The supplementary material details this post-hoc selection rule.

\begin{table}[!t]
\caption{Cross-view retrieval on 15,609 unique queries and 25,018 maps (\%). K/U: Known/Unknown. $*$ two-pass attention adaptation, $\dagger$ north-trained CIPER, $\ddagger$ released WBL variant. Known supplies north/level alignment, Unknown uses raw panoramas with 16 fixed heading hypotheses. Higher values are better.}
\label{tab:retrieval}
\centering\small
\setlength{\tabcolsep}{3pt}
\begin{tabular*}{\linewidth}{@{\extracolsep{\fill}}llrrrrr@{}}
\toprule
 & & \multicolumn{5}{c}{Retrieval rates (\%) }\\
\cmidrule(lr){3-7}
 & Method & R@1 & R@5 & R@10 & R@1\% & Hit@1\\
\midrule
K & Sample4Geo~\cite{deuser2023sample4geo} & 70.72 & 92.77 & 95.25 & 98.97 & 89.43\\
 & AuxGeo~\cite{xia2025cross} & 71.33 & 92.49 & 94.89 & 98.77 & 88.22\\
 & TransGeo~\cite{zhu2022transgeo}$^*$ & 39.11 & 67.51 & 76.02 & 96.74 & 54.07\\
 & CIPER~\cite{jeon2026ciper}$^\dagger$ & 24.72 & 49.32 & 59.73 & 92.59 & 34.03\\
 & VimGeo-WBL~\cite{huang2025vimgeo}$^\ddagger$ & 40.96 & 67.63 & 75.40 & 94.34 & 57.00\\
\midrule
U & Sample4Geo & 63.19 & 84.06 & 88.28 & 97.57 & 78.64\\
 & AuxGeo & 63.62 & 84.20 & 88.19 & 97.00 & 77.80\\
 & TransGeo$^*$ & 17.80 & 35.63 & 44.04 & 83.05 & 24.15\\
 & CIPER$^\dagger$ & 8.98 & 20.81 & 27.65 & 72.56 & 12.42\\
 & VimGeo-WBL$^\ddagger$ & 21.50 & 40.20 & 48.30 & 83.58 & 28.69\\
\bottomrule
\end{tabular*}
\end{table}

\begin{table*}[!t]
\caption{Correct-map metric localization (3DoF) on all 15,609 test queries per setting. Known supplies orientation, and yaw is scored only in Unknown. XY errors are in meters, yaw in degrees, and joint success requires XY$<5$\,m and yaw$<5^\circ$. FG$^2$ uses official code and checkpoints. Lower errors and higher success rates are better.}
\label{tab:localization}
\centering\small
\setlength{\tabcolsep}{2pt}
\begin{tabular*}{\textwidth}{@{\extracolsep{\fill}}lrrrrrrr@{}}
\toprule
 & \multicolumn{2}{c}{Known XY (m) } & \multicolumn{2}{c}{Unknown XY (m) } & \multicolumn{2}{c}{Unknown yaw ($^\circ$) } & Unknown joint \\
\cmidrule(lr){2-3}\cmidrule(lr){4-5}\cmidrule(lr){6-7}
Method & Mean & Median & Mean & Median & Mean & Median & Success (\%)\\
\midrule
CCVPE~\cite{xia2023convolutional} & 8.24 & 2.34 & 7.16 & 2.67 & 32.99 & 9.01 & 23.83\\
FG$^2$~\cite{xia2025fg} & 2.73 & 1.63 & 6.52 & 2.65 & 35.32 & 2.41 & 60.71\\
ViewBridge~\cite{xia2025viewbridge} & 2.83 & 1.81 & 4.22 & 2.33 & 10.72 & 1.74 & 78.04\\
Loc$^2$~\cite{xia2026loc} & 3.61 & 1.90 & 4.36 & 1.92 & 10.77 & 1.94 & 73.93\\
CIPER~\cite{jeon2026ciper} & 7.76 & 5.96 & 8.69 & 6.55 & 23.31 & 6.55 & 16.87\\
\bottomrule
\end{tabular*}
\end{table*}

\subsection{3D generation and reconstruction}
The regional scenes support evaluating pretrained satellite-conditioned generators through surface height and held-out ground views. Adapted baselines use overhead imagery and initial panorama metadata, including later target locations, for a coarse vertical datum. Generators receive no reference-cloud or DSM samples, and target RGB is withheld. Generated outputs are assessed within the recorded geographic bounds against common reference geometry and target identities.

Models run independently per scene. Evaluation uses the scene registration rather than retrieval or metric localization predictions. Each eligible sequence contributes its middle panorama, requiring accepted registration, an available sky mask, and a camera within the scene. Frozen task lists reserve source representatives for additional ground-input studies and identify the remaining representatives as targets. Selected source and target panoramas have distinct IDs and route labels within each scene. Full routes may share unscored frames, and geographic groups track cross-package repeats. Ground-input comparisons retain these target lists, with the supplied elevations, RGB, and camera conditions recorded for each setting.

Geometry uses a 1\,m digital surface model (DSM) grid over the recorded scene bounds. The aerial-reference DSM requires at least three cloud points per valid cell and uses maximum height. Predictions use alpha-normalized expected height from a common nadir projection. Let $V$ be valid reference cells and $O$ the common reference/prediction support. MAE and RMSE use $O$. Coverage is $|O|/|V|$. Missing predictions count as failures for height-threshold accuracy. DSM errors are computed directly in the shared height reference, without fitting a vertical offset to align predictions with the reference DSM.

Ground-view evaluation applies one surface-relative camera rule to all three baselines. Reference XY, orientation and intrinsics are retained, while camera height is anchored to each predicted local ground surface. Predictions are compared with held-out real photographs using PSNR, SSIM~\cite{wang2004ssim}, and NonSky PatchLPIPS-Alex (PLP)~\cite{zhang2018perceptual} on fixed non-sky support. These scores jointly reflect geometric and photometric agreement under this convention. Unsupported targets remain in scoring. Views are averaged within scenes, then scenes equally. The supplementary material details the camera and rendering settings.

\section{Benchmark Evaluation}
\label{sec:experiments}

\begin{table}[!t]
\caption{Exploratory retrieved-map metric localization on all Unknown queries using frozen localizer predictions. Entries give selected-map R@1 / joint pose success (\%). S4G: Sample4Geo~\cite{deuser2023sample4geo}, VB: ViewBridge~\cite{xia2025viewbridge}. Higher values are better. FG$^2$ uses official two-stage inference and native RANSAC.}
\label{tab:cascade}
\centering\small
\setlength{\tabcolsep}{4pt}
\begin{tabular*}{\linewidth}{@{\extracolsep{\fill}}llrrr@{}}
\toprule
 & & \multicolumn{3}{c}{R@1 / joint success (\%) }\\
\cmidrule(lr){3-5}
Retriever & Localizer & $K=1$ & $K=5$ & $K=10$\\
\midrule
S4G & VB & 63.19/64.39 & 64.02/65.10 & 63.57/65.16\\
S4G & FG$^2$ & 63.19/49.32 & 62.77/50.09 & 61.50/50.64\\
AuxGeo & VB & 63.62/63.92 & 63.66/64.37 & 63.23/64.62\\
AuxGeo & FG$^2$ & 63.62/49.27 & 62.99/49.95 & 61.19/50.39\\
\bottomrule
\end{tabular*}
\end{table}

\begin{table*}[!t]
\caption{Pretrained 3D models on 159 scenes (scene means). Geometry uses a common 1\,m aerial-reference DSM grid. Ground views use the same surface-relative camera rule. $\dagger$ Built-in super-resolution with black-background adaptation. PLP is masked PatchLPIPS-Alex. SSIM and PLP are dimensionless. Lower MAE, RMSE, and PLP are better, while other metrics favor higher values.}
\label{tab:modeling}
\centering\small
\setlength{\tabcolsep}{3pt}
\begin{tabular*}{\textwidth}{@{\extracolsep{\fill}}lrrrrrrrr@{}}
\toprule
 & \multicolumn{5}{c}{Regional geometry} & \multicolumn{3}{c}{Surface-relative rendering}\\
\cmidrule(lr){2-6}\cmidrule(lr){7-9}
Method & MAE (m) & RMSE (m) & Cov. (\%) & Acc.$<2.5$\,m (\%) & Acc.$<7.5$\,m (\%) & PSNR (dB) & SSIM & PLP\\
\midrule
Sat2Density++~\cite{qian2026sat2densitypp}$^\dagger$ & 11.30 & 16.87 & 99.79 & 26.29 & 57.68 & 11.82 & 0.3703 & 0.7040\\
Sat3DGen~\cite{qian2026sat3dgen}$^\dagger$ & 9.07 & 13.46 & 99.88 & 31.68 & 60.94 & 11.61 & 0.2045 & 0.6014\\
EarthCrafter~\cite{liu2025earthcrafter} & 13.68 & 19.17 & 96.92 & 22.04 & 52.13 & 10.43 & 0.3189 & 0.6677\\
\bottomrule
\end{tabular*}
\end{table*}

All 159 scenes are evaluated using representative published methods and their pretrained weights, without neural training or fine-tuning on GeoCouple. Retrieval and metric localization weight queries equally, modeling weights scenes equally, and paired uncertainty uses geographic groups. The supplementary material provides method configurations, pretraining sources, and city-wise results.

\subsection{Retrieval and metric localization}
Table~\ref{tab:retrieval} reports designated-positive recall and geographic coverage through Hit@1. Their difference distinguishes exact map selection from retrieval of another covering map. Table~\ref{tab:localization} evaluates metric localization given the designated map. FG$^2$ uses official code and checkpoints.

\begin{figure}[!t]
\centering
\includegraphics[width=\linewidth]{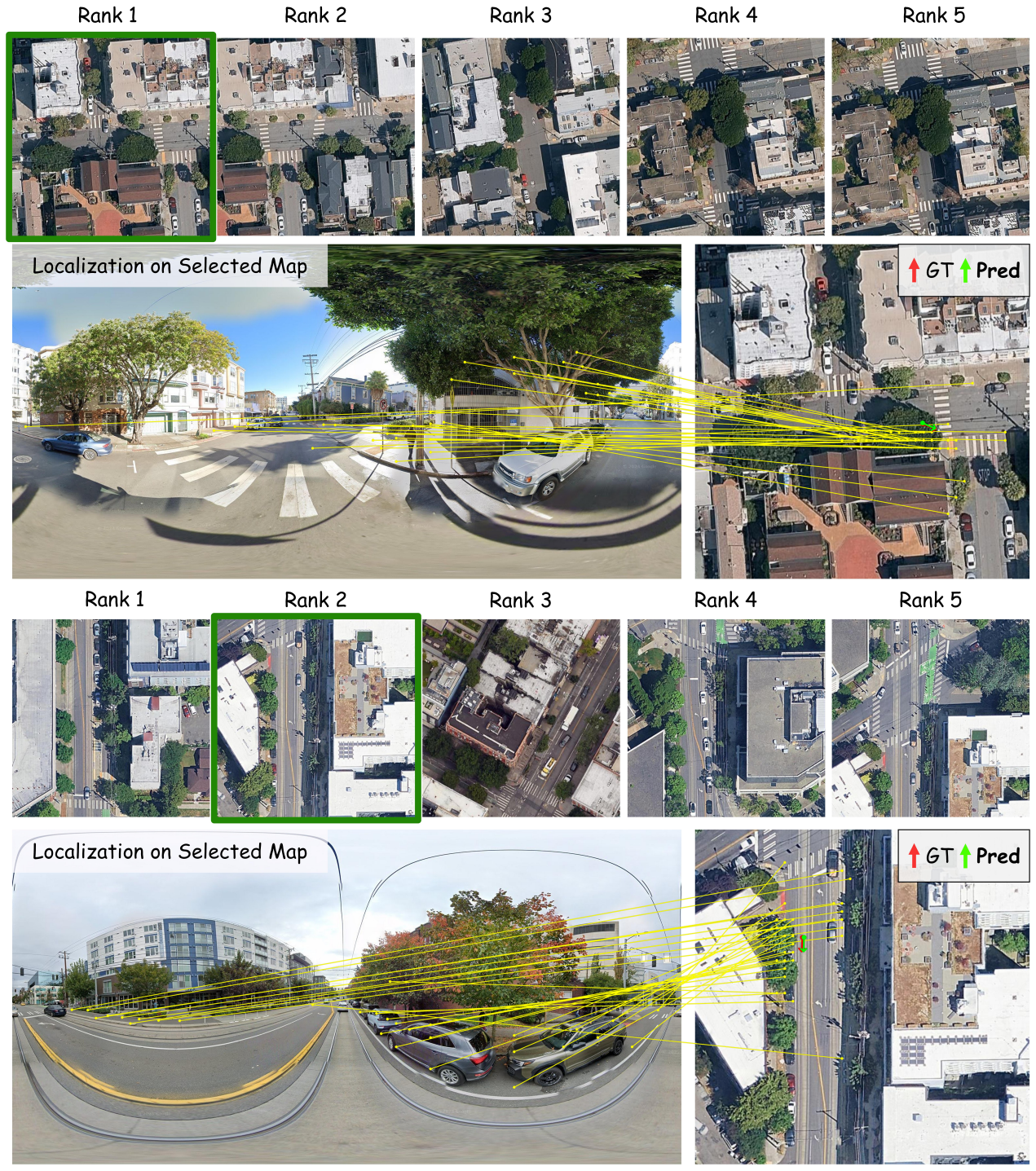}
\caption{AuxGeo cross-view retrieval and ViewBridge metric localization in the Unknown setting. Green borders mark correct maps: Top1 succeeds above, while Top1 fails below and the correct map is retrieved at Rank2 within Top5. Localization panels show yellow match lines and reference (red) and predicted (green) camera poses.}
\label{fig:localization}
\end{figure}

\begin{figure}[!t]
\centering
\includegraphics[width=\linewidth]{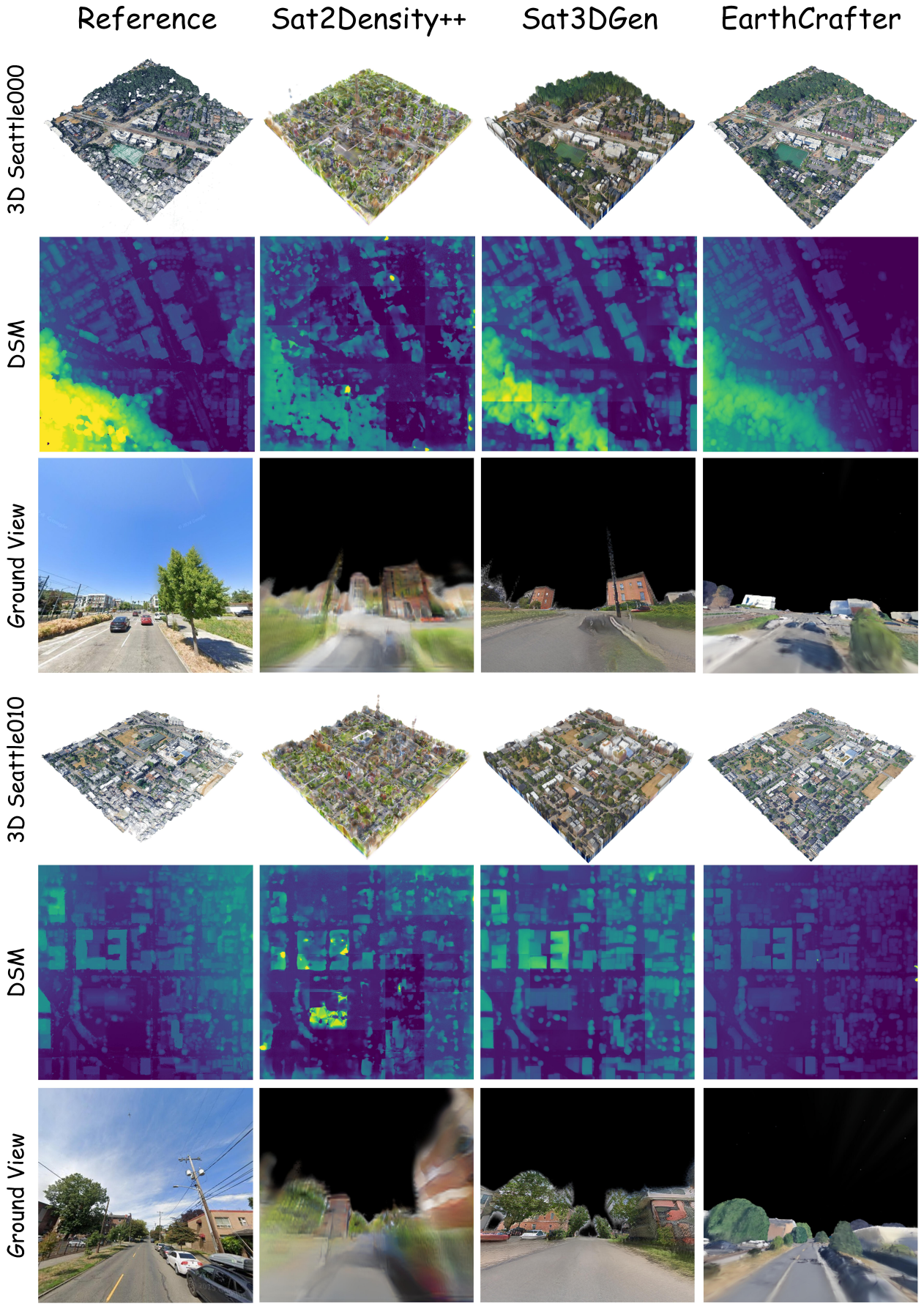}
\caption{Regional 3D models, DSMs (0-65\,m), and surface-relative ground-view comparisons in Seattle000 (top) and Seattle010 (bottom). Columns: reference, Sat2Density++, Sat3DGen, EarthCrafter. The reference column shows aerial-reference geometry and real ground photographs. All columns cover the same geographic footprint and use a common DSM color scale.}
\label{fig:modeling}
\end{figure}

Retrieved-map metric localization evaluates placement on maps returned by retrieval (Table~\ref{tab:cascade}). With Sample4Geo and ViewBridge, Top5 selection changes joint success from 64.39\% to 65.10\%, compared with the analysis-only oracle of 74.67\%. The oracle gap indicates viable pose candidates that the selector does not recover.

\subsection{3D generation and reconstruction}

Table~\ref{tab:modeling} compares pretrained Sat2Density++, Sat3DGen, and EarthCrafter on all 159 scenes, with qualitative examples in Figure~\ref{fig:modeling}. The metrics characterize regional height agreement and street-level rendering quality under the common evaluation protocol. Reporting height and image agreement separately keeps the benchmark sensitive to both regional structure and the appearance visible from street level. Sat2Density++ and Sat3DGen are pretrained on VIGOR, whose geographic coverage overlaps GeoCouple. Seattle is excluded from Sat3DGen training.

EarthCrafter's separate structure and appearance components allow additional ground-input studies to examine elevation and RGB constraints independently~\cite{liu2025earthcrafter}. These comparisons are reported in the supplementary material.

\subsection{Scope and limitations}
GeoCouple covers road-accessible urban environments in four US cities. Geometry and camera labels are checked against the aerial reference through numerical screening and projection inspection, without independent surveying of absolute geographic accuracy. Temporal differences can affect ground-view scores. Results reflect method-specific pretraining exposure.

\section{Conclusion}
\label{sec:conclusion}
GeoCouple frames a next step for cross-view research in remote sensing: assembling dispersed observations into regional resources for urban modeling and analysis. We translate this goal into data requirements, a construction protocol, and a benchmark for spatial association and regional model evaluation. A shared aerial reference connects satellite imagery, corrected ground cameras, and multiple street routes within reusable scenes. The protocol specifies how these scenes are organized, registered, and qualified, providing common rules for extension to new regions. Together, the benchmark and construction specification support research into how geographic observations can be associated, selected, and jointly used beyond localization.

{
  \small
  \bibliographystyle{ieeenat_fullname}
  \bibliography{main}
}
\end{document}